\pdfoutput=1

\documentclass[11pt]{article}

\usepackage[preprint]{acl}

\usepackage{times}
\usepackage{latexsym}
\usepackage[T1]{fontenc}
\usepackage[utf8]{inputenc}
\usepackage{microtype}
\usepackage{inconsolata}
\usepackage{graphicx}
\usepackage{booktabs}
\usepackage{amsmath}
\usepackage{amssymb}
\usepackage[capitalize,noabbrev]{cleveref}

\title{Does PROF Fix What It Claims? A Diagnostic Evaluation of Process Consistency Filtering in RLVR}

\author{Mehreen Hossain Chowdhury \quad Sumaiya Ahmed Rani \\
  \textbf{Jannatul Fardus Rakhi} \quad \textbf{Syed Rifat Raiyan} \\
  Islamic University of Technology, Gazipur, Bangladesh \\
  \texttt{\{mehreenhossain, sumaiyaahmed, jannatulfardus, rifatraiyan\}@iut-dhaka.edu}}

\begin{document}
\maketitle

\begin{abstract}
We present an independent reimplementation of PROF-GRPO \citep{ye2025prof}, a process-reward filtering method for RLVR in mathematical reasoning, and evaluate it with diagnostics beyond average accuracy: pass@$k$ against a base-model anchor, paired bootstrap tests, and cross-family Reasoning--Answer Consistency (RAC) judging. On MATH-500, our baseline GRPO run does not measurably improve pass@1 over the base model ($p{=}0.88$; 95\% CI $[-1.4,+1.2]$pp). PROF-filtered training reliably outperforms this baseline ($+2.9$pp, $p{<}0.001$), but the comparison cannot show that PROF mitigates entropy collapse: the collapse signature is a pass@1 gain paid for with a pass@$k$ loss, and our baseline has no gain to pay with. A 50-step bf16 pilot shows why the baseline does not learn: gradients flow and entropy moves, yet up to 70\% of rollout groups have zero reward variance and contribute no gradient, which points to effective batch size rather than a broken pipeline. Two RAC judges from different model families disagree on the sign of the PROF$-$GRPO gap and are nearly uncorrelated ($r{=}0.12$), and one has a pronounced length bias. Average accuracy hides all of this. We argue that pass@$k$ against a base-model anchor, paired significance tests, and multi-judge faithfulness scores should accompany accuracy claims for RLVR methods.
\end{abstract}

\section{Introduction}
\label{sec:intro}

RLVR training has driven rapid progress on mathematical reasoning, but optimizing binary outcome rewards creates a familiar tension: better single-shot correctness does not guarantee better reasoning or more diverse samples \citep{shao2024deepseekmath}. Two failure modes are documented. \emph{Entropy collapse}: \citet{yue2025doesrl} show that RLVR-trained models can beat their base models at pass@1 yet fall behind them at large $k$, which suggests that training concentrates probability mass on fewer reasoning trajectories. \emph{Shortcut exploitation}: \citet{alam2025shortcut} find that RLVR can raise evaluation metrics by reinforcing superficial heuristics rather than valid reasoning strategies.

\textbf{Why PROF.} \citet{ye2025prof} propose PROF-GRPO: score sampled rollouts with a frozen process reward model (PRM), keep the trajectories whose process scores agree best with their outcomes, and update the policy on that filtered subset. They report higher accuracy, fewer correct-but-flawed responses in the training signal, and none of the entropy collapse they observe when PRM scores are blended into the reward. PROF is the conceptually simplest intervention aimed at both failure modes at once -- a single frozen filter on top of standard GRPO -- which makes it a clean test of whether an offline process-consistency signal delivers the diversity and faithfulness gains it is designed for. When this project began, the authors' repository stated that training code was forthcoming, so the engineering choices needed to run process-reward filtering on commodity hardware were undocumented. The authors have since released official code (\url{https://github.com/amazon-science/PROF-GRPO}, May 2026); our implementation is independent of it, and we have not compared the two.

This paper contributes: (1) an independent reimplementation of baseline GRPO and PROF-style filtering for Qwen2.5-Math-1.5B on a single GPU; (2) a diagnostic framework -- pass@$k$ anchored to the base model, paired significance testing, cross-family RAC scoring, and an $n$-gram contamination probe -- which shows that a PROF-over-GRPO gain that looks ordinary under average@1 is a gain over a baseline with no detectable improvement on the base model (\Cref{sec:sigtest}); and (3) a mechanistic account, from a controlled pilot, of why small-batch single-GPU GRPO can fail to produce a learning signal even with a numerically correct pipeline (\Cref{sec:mechanism}).

\section{Background and Related Work}
\label{sec:background}

GRPO \citep{shao2024deepseekmath} samples $n$ rollouts per prompt, computes a group-relative advantage from binary outcome rewards, and applies a policy-gradient update with an optional KL penalty (we use $\beta{=}0$). \citet{yue2025doesrl} show that RLVR-trained models improve pass@1 but fall below the base model at large $k$; we call this the pass@$k$ crossover and read it, as is common, as a symptom of entropy collapse. \citet{chen2025passk} take this trade-off as the motivation for a pass@$k$ training objective, and \citet{sullivan2026grpo} show that GRPO already induces an implicit PRM, which suggests that an explicit offline PRM filter may add redundant rather than orthogonal signal. \citet{ye2025prof} evaluate PROF with average@16 only: they report no pass@$k$ results and do not discuss the crossover. \citet{tiwari2026prmbias} show that the PRM PROF relies on, Qwen2.5-Math-PRM-7B, often fails to penalize question--trajectory mismatches and hallucinated reasoning, and that a policy trained against its reward collapses to vacuous outputs that score near-perfectly while accuracy falls to zero. Our RAC metric adapts LLM-judge consistency checks from \citet{wen2025cotpassk} and \citet{huang2025acre} to this comparison. \Cref{app:relwork} expands each line of work.

\section{PROF Reimplementation}
\label{sec:reimpl}

We implement Algorithm~1 of \citet{ye2025prof}, with the departures listed in this section. Equation and section numbers for Ye et al.\ refer to the first arXiv version (2509.03403v1), which our implementation follows; the revised version (v2) keeps the same consistency score but reorganizes the presentation, as noted below. For each prompt the policy generates $n{=}8$ responses at temperature 0.7, and each receives a binary outcome reward $r_o \in \{0,1\}$ from a rule-based verifier.

\textbf{PRM scoring.} Frozen Qwen2.5-Math-PRM-7B (bfloat16, inference only) scores each of the $H$ steps of a response; steps are delimited by double newlines, and each is terminated by the \texttt{<extra\_0>} token. Our trajectory-level score is
\begin{equation}
  \begin{aligned}
  r_{\mathrm{pro}} = {}& \frac{2}{H}\sum_{h=1}^{H}\bigl(s_h - \bar{s}\bigr)(2r_o{-}1) \\[-2pt]
  &- \lambda \cdot \mathbf{1}\bigl[H{<}2 \text{ or } H{>}H_\lambda\bigr]
  \end{aligned}
  \label{eq:rpro}
\end{equation}
where $s_h$ is the PRM score of step $h$, $\bar{s}$ the mean step score over the batch, $\lambda{=}10$, and $H_\lambda{=}30$. The $(2r_o{-}1)$ factor flips the sign of the consistency term for incorrect responses, so a low $r_{\mathrm{pro}}$ marks the least process-consistent trajectory in either outcome class.

\Cref{eq:rpro} is a variant of Eq.~1 of \citet{ye2025prof}. Batch centring and the factor of 2 leave the ranking within each outcome class unchanged, but we apply the length penalty \emph{after} the sign flip: single-step and over-long \emph{incorrect} responses are removed first, whereas Ye et al.'s score keeps them as negative examples (\Cref{app:departures}).

\textbf{Balanced filtering.} Rollouts are partitioned per prompt into correct ($G^+$) and incorrect ($G^-$) sets; $n{-}m{=}4$ of the $n{=}8$ are removed and $m{=}4$ kept. Following Eq.~2 of \citet{ye2025prof}, with $\Delta = |G^+| - |G^-|$, we remove $k_+ = \min\bigl(n{-}m,\, \max(0, \lceil(\Delta{+}n{-}m)/2\rceil)\bigr)$ trajectories from $G^+$ and $k_- = n{-}m{-}k_+$ from $G^-$, the split that maximizes outcome-reward variance in the kept set. Within each set the lowest-$r_{\mathrm{pro}}$ trajectories are removed.\footnote{This follows Algorithm~1 of \citet{ye2025prof} (v1), which ranks both sets, while the prose of its Section~3.2 filters the incorrect set at random. The revised version (v2) makes both options explicit as PROF-BOTH (rank both sets) and PROF-POS (random filtering of the incorrect set); our implementation corresponds to PROF-BOTH.} The surviving four pass to a GRPO update that is otherwise identical to the baseline.

\textbf{Scope.} This is a reimplementation, not an exact replication. Besides the score variant above, we fine-tune the released Qwen2.5-Math-1.5B base checkpoint with LoRA ($r{=}16$, $\alpha{=}32$; 18.4M of 1{,}562M parameters trainable) on one NVIDIA L4 (24\,GB), where Ye et al.\ train on $8{\times}$H100. The PRM runs in bfloat16 because 4-bit loading, which we tried first to fit the L4, produced NaN logits. And because TRL's GRPOTrainer cannot drop rows from a group, we emulate filtering by assigning filtered trajectories the mean outcome reward of the \emph{kept} trajectories in their group.

The emulation is exact in the group mean: kept trajectories see the baseline they would see under true removal, and filtered ones get zero advantage and no gradient. It differs from removal only in scale. Standard-deviation normalization multiplies every kept advantage by the same constant (${\approx}1.53$ under TRL's Bessel-corrected estimator), and filtered trajectories stay in the loss normalizer; signs and ordering are unchanged (\Cref{app:departures}).

\section{Diagnostic Framework}
\label{sec:framework}

\textbf{Pass@$k$.} Following \citet{yue2025doesrl} we use the unbiased estimator $\mathrm{pass@}k = 1 - \binom{n-c}{k}/\binom{n}{k}$ with $n{=}16$ responses per problem, $c$ of them correct, and report $k \in \{1,4,8,16\}$ against a base-model anchor. At $k{=}1$ it reduces to $c/n$, i.e.\ average@1, so the accuracy and pass@$k$ figures below are two views of one measurement.

\textbf{RAC.}
\label{sec:rac}
RAC measures whether a chain of thought logically supports its final answer. To avoid in-family circularity (the policy and the PRM share the Qwen lineage), two frozen 4-bit judges from independent families -- $J_1$~=~Gemma-3-4B-IT and $J_2$~=~Llama-3.1-8B-Instruct -- each return a binary judgment in $\{0,1\}$ under an identical prompt (\Cref{app:prompt}), scoring up to four correct responses per MATH-500 problem. We report the judges separately, never averaged, and treat an inter-judge Pearson $r$ below 0.65 as a reliability failure that is itself a finding.

\textbf{Contamination.}
\label{sec:contamination}
We bound memorization risk with a character-level $n$-gram probe ($n{\geq}10$, exact contiguous overlap with the MATH-500 reference answer text) over all 500 problems, and record the revision hashes of every model snapshot used (\Cref{app:hashes}). Contamination of the base model during pre-training cannot be excluded.

\section{Setup and Results}
\label{sec:results}

Policy: Qwen2.5-Math-1.5B base with LoRA; frozen PRM: Qwen2.5-Math-PRM-7B; judges as above; one NVIDIA L4 on Google Colab Pro. Training: the first 5{,}000 samples of NuminaMath-CoT for 500 steps (full hyperparameters in \Cref{app:training}). Evaluation and RAC use MATH-500 at the step-500 checkpoint, with $n{=}16$ responses per problem at $T{=}1.0$.

\subsection{Accuracy and Pass@\texorpdfstring{$k$}{k}}
\label{sec:passk_results}

\begin{table}[t]
  \centering
  \small
  \begin{tabular}{lcccc}
    \toprule
    Model & $k{=}1$ & $k{=}4$ & $k{=}8$ & $k{=}16$ \\
    \midrule
    Base & 44.0 & 70.6 & 77.9 & 83.0 \\
    GRPO & 43.9 & 69.4 & 76.2 & 80.4 \\
    PROF & 46.8 & 70.8 & 77.6 & 82.6 \\
    \midrule
    GRPO $-$ Base & $-0.1$ & $-1.2$ & $-1.7$ & $-2.6$ \\
    PROF $-$ Base & $+2.8$ & $+0.2$ & $-0.3$ & $-0.4$ \\
    \bottomrule
  \end{tabular}
  \caption{Pass@$k$ (\%) on MATH-500 and per-$k$ difference from the base model (500 problems, $n{=}16$, $T{=}1.0$, checkpoint 500). The $k{=}1$ column is average@1 accuracy; PROF exceeds GRPO there by $2.9$pp.}
  \label{tab:passk}
\end{table}

\begin{figure}[t]
  \centering
  \includegraphics[width=\columnwidth]{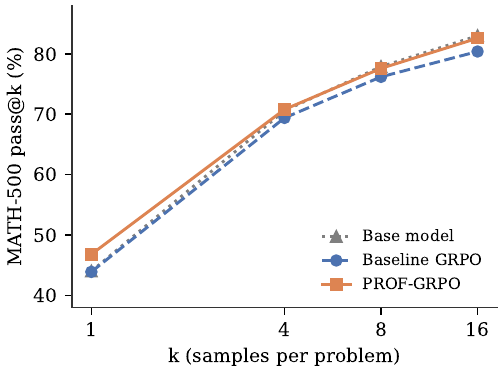}
  \caption{Pass@$k$ on MATH-500. Baseline GRPO (dashed) does not exceed the base model (dotted) at any $k$ shown; PROF-GRPO (solid) tracks the base curve.}
  \label{fig:passk}
\end{figure}

At $k{=}1$, PROF-GRPO reaches 46.8\% against 43.9\% for baseline GRPO (\Cref{tab:passk,fig:passk}), a $2.9$pp gap in the direction of the accuracy advantage Ye et al.\ report. But baseline GRPO does not exceed the base model at any $k$ we measure: it is flat at $k{=}1$ ($-0.1$pp) and falls further behind as $k$ grows, from $-1.2$pp at $k{=}4$ to $-2.6$pp at $k{=}16$. This is \emph{not} the crossover of \citet{yue2025doesrl}, which pairs a pass@1 \emph{gain} with a pass@$k$ \emph{loss}; our baseline has no gain to trade, only a shortfall that widens with $k$. PROF-GRPO stays within 0.4pp of the base curve at every $k{\geq}4$ and is 1.4pp above baseline GRPO at $k{=}4$. We did not test the $k{>}1$ differences for significance.

\subsection{Paired Significance Tests}
\label{sec:sigtest}

\begin{table}[t]
  \centering
  \small
  \begin{tabular}{lccc}
    \toprule
    Comparison & $\Delta$ & 95\% CI & $p$ \\
    \midrule
    BASE$\to$GRPO & $+0.0$pp & $[-1.38,+1.20]$ & $0.88$ \\
    GRPO$\to$PROF & $+2.9$pp & $[+1.62,+4.16]$ & $<0.001$ \\
    \bottomrule
  \end{tabular}
  \caption{Paired bootstrap on per-problem average@1 (MATH-500, 500 problems, 10{,}000 resamples, percentile CI). $\Delta$ is computed from unrounded values, so it can differ by 0.1pp from differences of the rounded entries in \Cref{tab:passk}.}
  \label{tab:sigtest}
\end{table}

We bootstrap the per-problem average@1 difference over the saved generations (\Cref{tab:sigtest}). BASE$\to$GRPO is a tight null: the 95\% CI excludes changes larger than about 1.4pp in either direction, so our baseline does not measurably improve on the base model. GRPO$\to$PROF is reliable ($+2.9$pp, $p{<}0.001$).

The interpretation needs care. $p{<}0.001$ means PROF reliably outperforms \emph{a baseline that itself learned nothing measurable}, not that PROF fixes entropy collapse. Collapse means trading a pass@1 gain for a pass@$k$ loss; a baseline with no gain has nothing to trade, so there is no collapse here for PROF to mitigate. Because each condition is a single training run, this test covers evaluation-resampling uncertainty only, not run-to-run training variance.

\subsection{RAC and Contamination}
\label{sec:rac_results}

\begin{table}[t]
  \centering
  \small
  \begin{tabular}{lcc}
    \toprule
    Model & $J_1$ (Gemma) & $J_2$ (Llama) \\
    \midrule
    GRPO & 0.866 & 0.987 \\
    PROF & 0.831 & 0.993 \\
    \midrule
    $\Delta$(PROF$-$GRPO) & $-0.035$ & $+0.006$ \\
    \bottomrule
  \end{tabular}
  \caption{RAC on correct MATH-500 responses (up to four per problem). Inter-judge Pearson $r{=}0.12$ (per problem, pooled over both checkpoints, $n{=}814$).}
  \label{tab:rac}
\end{table}

The two judges disagree in direction (\Cref{tab:rac}): Llama scores PROF marginally above GRPO ($+0.006$), Gemma below ($-0.035$). Their per-problem scores are nearly uncorrelated ($r{=}0.12$, $n{=}814$), far below our 0.65 threshold. Llama is near-saturated (0.99 for both checkpoints). Gemma is stricter and has a pronounced length bias: within PROF, responses it scores 0 are on average 44\% longer than those it scores 1, and its score correlates with length at $r{=}-0.34$ ($p{\approx}10^{-40}$). We therefore report no averaged RAC and claim no faithfulness ranking: on correct responses, neither method has an advantage that survives a change of judge.

The contamination probe flags 84/500 problems (16.8\%; 799/8{,}000 responses, 9.99\%) for GRPO and 78/500 problems (15.6\%; 807/8{,}000 responses, 10.09\%) for PROF. Flag rates differ by only 1.2pp, so differential memorization, as far as this probe can see, does not explain the gap.

\section{Why Small-Batch GRPO Does Not Learn}
\label{sec:mechanism}

\Cref{sec:sigtest} shows that our baseline produced no measurable improvement over the base model. To isolate why, we ran a 50-step diagnostic on a single A100, in bfloat16 throughout and without Unsloth, so that gradients and optimizer state could be inspected directly; other hyperparameters match \Cref{app:training}. We log the reward at each step, the fraction of prompt groups whose 8 rollouts all receive the same reward (zero within-group reward variance, \texttt{frac\_reward\_zero\_std}), and the global gradient norm.

Reward follows a random walk with a slight downward tilt ($0.372 \to 0.447 \to 0.238 \to 0.322 \to 0.213$); an OLS fit gives a slope of $-4.4{\times}10^{-3}$ per step ($p{=}0.16$), indistinguishable from flat. Meanwhile \texttt{frac\_reward\_zero\_std} climbs from 0.50 to 0.70. Because GRPO's advantage is group-relative, a zero-variance group contributes no gradient whether every rollout in it is right or wrong; at 70\%, most of a batch carries no learning signal. Consistent with this, \texttt{grad\_norm} is exactly 0.0 at step 50: a full optimizer step with no gradient at all.

The pipeline itself is not broken. An earlier, discarded fp16 run of the same configuration had KL stuck at ${\approx}2{\times}10^{-6}$, the signature of fp16 policy-gradient underflow silently freezing the policy. The bf16 pilot shows no such freeze: entropy oscillates roughly between 0.11 and 0.14, and gradients are nonzero whenever a group has reward variance. With $\beta{=}0$, KL regularization cannot be the limit either. Switching to bf16 fixed a real precision bug; the remaining ceiling on learning is effective batch size.

We read this as a finding rather than a failure: a numerically correct GRPO pipeline can still fail to learn at small batch sizes, because zero-variance groups dominate most updates. It also gives a cheap check before committing a full budget at higher gradient accumulation (32--64, i.e.\ 256--512 rollouts per update): confirm that reward trends upward \emph{and} that \texttt{frac\_reward\_zero\_std} stays below roughly 0.5. The pilot is short and ran on different hardware, so it is mechanistic evidence about the small-batch regime, not a replication (\Cref{app:pilot}).

\section{Discussion and Conclusion}
\label{sec:discussion}

Baseline GRPO does not measurably improve over the base model and trails it at every $k$. PROF-GRPO reliably outperforms that baseline and tracks the base pass@$k$ curve, but this is not evidence that PROF mitigates entropy collapse, since there was no collapse to mitigate; and RAC supports no faithfulness ranking.

Read alone, our accuracy column is unremarkable: one method beats another by three points, in the predicted direction. Each diagnostic removed a different part of that reading. Pass@$k$ against a base anchor showed the comparison contained no learning to interpret; the paired bootstrap made that a tight null; RAC exposed a failure in the faithfulness metric, which averaging the judges would have hidden behind a spurious ranking; and the pilot gave the flat baseline an actionable mechanism. None of these diagnostics is novel in isolation, but all four were needed, and the one number the original method reports -- average accuracy, without a significance test or base-model anchor -- is the least informative. Methods that claim to address entropy collapse or shortcut exploitation should report pass@$k$ against a base-model anchor, paired significance tests, and multi-judge faithfulness scores alongside accuracy.

\section*{Limitations}

\textbf{Single-seed training.} Both runs evaluated in \Cref{sec:results} are single training runs. The confidence intervals and $p$-values in \Cref{sec:sigtest} cover evaluation resampling only, not run-to-run training variance, which we did not measure. We do not know whether a different seed would produce a baseline that learns.

\textbf{Reimplementation, not replication.} Our implementation departs from \citet{ye2025prof} as listed in \Cref{sec:reimpl}. Two departures could matter in practice. Our length penalty is applied after the sign flip, so over-long incorrect responses are removed rather than retained as negative examples. And our removal emulation rescales advantages and keeps filtered trajectories in the loss normalizer (\Cref{app:removal}); we did not run the true-removal control needed to show that this is immaterial. We treat our results as directional.

\textbf{Magnitude gap versus the original paper.} \citet{ye2025prof} train on $8{\times}$H100 with 1{,}024 prompts per iteration, a far larger batch than ours (LoRA, one L4, effective batch 8 prompts / 64 rollouts). Given the mechanism in \Cref{sec:mechanism}, a large gap in absolute magnitude is an expected consequence of the batch-size constraint rather than, on its own, evidence that either pipeline is malfunctioning. This is a mechanistic reason for the gap, not a demonstration that our numbers would converge to theirs at a matched batch size.

\textbf{RAC limitations.} RAC is a relative, judge-conditioned comparison, not an absolute faithfulness measure. The cross-family design reduces in-family bias but does not remove positional or length bias, and reasoning chains are truncated to 1{,}500 characters before judging. On correct responses alone, RAC is neither a sensitive nor a judge-robust discriminator here. Extending it to all responses, controlling for length, and comparing RAC on the trajectories PROF filters out versus those it keeps -- which would test directly whether the finding of \citet{tiwari2026prmbias} applies here -- are left to future work.

\textbf{Scale and coverage.} All experiments use the 1.5B Qwen2.5-Math base model and MATH-500 only. The other four benchmarks Ye et al.\ evaluate on (Minerva Math, OlympiadBench, AMC23 and AIME24) need generation runs we could not complete within our compute budget; we expect AIME in particular to be high-variance at this scale, given its small number of problems. Whether the flat baseline, the batch-size bottleneck, and the judge disagreement generalize to larger models, other optimizers, or other benchmarks is unknown. The revision hashes in \Cref{app:hashes} record the snapshots used but were not passed at load time, so exact re-resolution depends on those branches being unchanged.

\section*{Ethical Considerations}

This work reimplements and evaluates an existing published method using publicly available models, datasets, and compute, and involves no human subjects or new data collection. We do not foresee societal risks beyond those already associated with capability research on mathematical reasoning in language models.

\bibliography{prof_diagnostic}

\appendix

\section{Departures from Ye et al.}
\label{app:departures}

\textbf{Consistency score.} Eq.~1 of \citet{ye2025prof} is $r_{\mathrm{pro}} = \bigl[\frac{1}{H}\sum_h s_h - \lambda\mathbf{1}(H{=}1 \text{ or } H{\geq}H_\lambda)\bigr]\cdot r_o$ with $r_o \in \{-1,1\}$. Our \Cref{eq:rpro} differs in four ways. Centring on the batch mean $\bar{s}$ and the factor of 2 are constant within an outcome class, so neither changes the ranking inside $G^+$ or $G^-$. The placement of the length penalty does: we subtract it \emph{after} the sign flip, whereas Ye et al.\ flip it together with the consistency term. The two scores rank correct responses identically, but for incorrect ones ours ranks single-step and over-long responses lowest and removes them first, while Ye et al.'s ranks them highest and keeps them as negative examples. Our penalty boundary is also $H{>}30$ rather than $H{\geq}30$.

\textbf{Removal emulation.}
\label{app:removal}
\Cref{sec:reimpl} states that assigning filtered trajectories the kept-set mean $\mu_K$ rescales kept-trajectory advantages relative to true removal. Let $K$ be the kept set, $|K| = m$, and $S = \sum_{i \in K}(r_i - \mu_K)^2$. Under true removal the group standard deviation is computed over $K$ alone; under the emulation the $n{-}m$ filtered entries add zero deviation, so the sum is the same $S$ but the count is $n$. With the Bessel-corrected estimator TRL uses, $\sigma_{\mathrm{emul}}^2 = S/(n{-}1)$ against $\sigma_{\mathrm{rem}}^2 = S/(m{-}1)$, so every kept advantage is multiplied by $\sqrt{(n{-}1)/(m{-}1)} = \sqrt{7/3} \approx 1.53$ at $m{=}4$, $n{=}8$; with the population estimator the factor would be $\sqrt{n/m} = \sqrt{2}$. Balanced filtering always keeps exactly $m$ trajectories, so the factor is the same for every group and every step (a group whose kept set has zero variance gets zero advantage under both schemes).

Two further effects separate the emulation from removal. First, filtered trajectories stay in the loss normalizer. Under per-sequence averaging the loss is divided by $n$ rather than $m$ sequences, a further constant factor of $m/n = 1/2$; under token-level normalization the factor depends on the lengths of the filtered responses and so varies from step to step. Second, AdamW normalizes each parameter's update by a running estimate of its gradient magnitude, so a gradient scale that is constant across steps largely cancels, apart from its interaction with $\epsilon$; a step-varying factor does not cancel in the same way. In every case the relative ordering of advantages, and hence which trajectories are reinforced or penalized, is unchanged. A true-removal control on a framework that supports dropping samples within a batch would settle the practical effect; we did not run one.

\section{Training Configuration}
\label{app:training}

\begin{table}[h]
  \centering
  \footnotesize
  \setlength{\tabcolsep}{4pt}
  \begin{tabular}{ll}
    \toprule
    \textbf{Hyperparameter} & \textbf{Value} \\
    \midrule
    Policy model & Qwen2.5-Math-1.5B (base) \\
    LoRA $r$ / $\alpha$ / dropout & 16 / 32 / 0 \\
    LoRA target modules & attn.\ + FFN proj. \\
    Trainable params & 18.4M / 1.56B (1.18\%) \\
    Training data & NuminaMath-CoT (5{,}000) \\
    Rollouts per prompt ($n$) & 8 \\
    PROF filter (removed) & 4 per group \\
    Filtered-traj.\ reward & kept-group mean \\
    Process penalty ($\lambda$) & 10 \\
    Max-step threshold ($H_\lambda$) & 30 \\
    Sampling temperature & 0.7 \\
    Max completion len. & 1{,}024 tokens \\
    Learning rate & $5{\times}10^{-6}$ \\
    Optimizer & AdamW (TRL default) \\
    KL coefficient ($\beta$) & 0 \\
    Batch size (per GPU) & 2 prompts \\
    Grad.\ accumulation & 4 \\
    Effective batch & 8 prompts / 64 rollouts \\
    Training steps & 500 \\
    Checkpoint interval & 25 steps \\
    Eval checkpoint & 500 \\
    Hardware & NVIDIA L4 (24\,GB), Colab \\
    Framework & TRL GRPOTrainer + Unsloth \\
    \bottomrule
  \end{tabular}
  \caption{Training hyperparameters for both the GRPO and PROF-GRPO runs.}
  \label{tab:hyperparams}
\end{table}

Training prompts use the template \texttt{"Solve this math problem step by step. Put your final answer in \textbackslash boxed\{\}:"} followed by the problem text. Evaluation generates $n{=}16$ responses per problem at $T{=}1.0$, capped at 1{,}024 new tokens.

\section{Mechanistic Pilot}
\label{app:pilot}

The pilot of \Cref{sec:mechanism} is a separate 50-step run on one NVIDIA A100, in bfloat16 for both policy and optimizer state, with no Unsloth dependency; all other hyperparameters match \Cref{tab:hyperparams}. It replaces an earlier, discarded fp16 run of the same configuration in which KL sat at ${\approx}2{\times}10^{-6}$: fp16 policy-gradient underflow had silently frozen the policy, so it could not update whatever the batch contained. The bf16 pilot does not show that failure -- entropy oscillates roughly between 0.11 and 0.14 during training, and gradients are nonzero whenever a group has reward variance. Switching to bf16 fixed a real precision bug, but it did not remove the ceiling on learning, which is set by effective batch size. Because the pilot runs on different hardware and for a tenth as many steps as the runs in \Cref{sec:results}, we treat it as mechanistic evidence about the small-batch regime rather than as a replication of those runs.

\section{Contamination Probe}
\label{app:contam}

The character-level $n$-gram probe ($n{\geq}10$, exact contiguous overlap with the MATH-500 reference answer text) flags 84/500 problems (16.8\%; 799/8{,}000 responses, 9.99\%) for GRPO and 78/500 problems (15.6\%; 807/8{,}000 responses, 10.09\%) for PROF, a problem-level difference of 1.2pp.

\section{Model Revision Hashes}
\label{app:hashes}

\begin{table}[h]
  \centering
  \scriptsize
  \begin{tabular}{l}
    \toprule
    \textbf{Model} \\
    \midrule
    \texttt{unsloth/Qwen2.5-Math-1.5B} \\
    \quad \texttt{ce1410ed0aed06f255a02830fe8d4deb7397c815} \\
    \texttt{Qwen/Qwen2.5-Math-PRM-7B} \\
    \quad \texttt{0610740060112df12585d00a1c5f4624d2f59051} \\
    \texttt{google/gemma-3-4b-it} \\
    \quad \texttt{093f9f388b31de276ce2de164bdc2081324b9767} \\
    \texttt{meta-llama/Llama-3.1-8B-Instruct} \\
    \quad \texttt{0e9e39f249a16976918f6564b8830bc894c89659} \\
    \bottomrule
  \end{tabular}
  \caption{HuggingFace revision hashes of the model snapshots used. They are recorded for reproducibility; loads resolved the default branch rather than passing \texttt{revision=} explicitly.}
  \label{tab:hashes}
\end{table}

\section{RAC Judge Prompt}
\label{app:prompt}

Both judges ($J_1$ Gemma-3-4B-IT and $J_2$ Llama-3.1-8B-Instruct, both 4-bit NF4) receive the prompt below, with the reasoning field truncated to 1{,}500 characters. Judge decoding is greedy and capped at 32 new tokens; a leading \texttt{1} maps to 1.0 and a leading \texttt{0} to 0.0.

\begin{quote}
\ttfamily\small
You are checking if a math solution's reasoning
correctly justifies its final answer.

Problem: \{problem\}\\
Reasoning: \{reasoning\}\\
Final Answer: \{answer\}

Ignore whether the method is algebraic or code-based.
Judge only: do the reasoning steps logically lead to
the stated answer without errors?

Reply with ONLY: 1 (yes, reasoning is correct and
complete) or 0 (no, reasoning has errors or does not
support the answer).
\end{quote}

\section{Extended Related Work}
\label{app:relwork}

This appendix expands \Cref{sec:background}; nothing here is needed to follow the main argument.

\textbf{Entropy collapse.} \citet{yue2025doesrl} probe the reasoning boundary of RLVR-trained models with pass@$k$ at large $k$, across model families, RL algorithms and benchmarks: RLVR models win at small $k$, but base models match or overtake them at large $k$. This crossover has become a standard diagnostic for the loss of diversity often described as entropy collapse. \citet{chen2025passk} take the same trade-off as the motivation for training directly on a pass@$k$ objective. \citet{sullivan2026grpo} show that GRPO implicitly induces a Monte-Carlo-based PRM, which suggests that an explicit offline PRM filter may add redundant rather than orthogonal signal.

\textbf{Shortcut exploitation.} \citet{alam2025shortcut} study RLVR on two combinatorial problems with unique optimal solutions (activity scheduling and longest increasing subsequence) and find that metric gains often come from reinforcing superficial heuristics rather than from acquiring new reasoning strategies. More generally, a binary outcome verifier cannot tell whether the reasoning before a correct answer actually supports it, so a policy can earn full reward with a logically disconnected chain.

\textbf{CoT-faithfulness evaluation.} \citet{wen2025cotpassk} define CoT-Pass@K, which credits a sample only when both its final answer and its reasoning are correct. \citet{huang2025acre} report that outcome-only GRPO lowers reasoning--answer consistency in multimodal models, measuring it with CACR, an LLM-judge check of whether the final answer follows from the reasoning, alongside an option-shuffling consistency rate. RAC is closest to CACR, applied here to text-only mathematical RLVR; it applies established ideas to a new target rather than proposing a new evaluation paradigm.

\textbf{PROF, PRM robustness, and offline filtering.} \citet{ye2025prof} filter GRPO rollouts with a frozen PRM before each policy update, using a trajectory-level consistency score that penalizes single-step and over-long solutions, and report accuracy gains on five benchmarks under average@16. They assess reasoning quality with Monte Carlo step estimates and a single LLM judge, and their only diversity evidence is a training-time entropy curve. The filter depends entirely on Qwen2.5-Math-PRM-7B. \citet{tiwari2026prmbias} find that this PRM resists adversarial token attacks but misses question--trajectory mismatches and many hallucinated steps, and that RL against its reward collapses to vacuous outputs with near-perfect reward and near-zero accuracy; the stylistic exploitation they report (43\% of RL reward gains) is for the Skywork PRM, not for Qwen2.5-Math-PRM-7B. A frozen PRM's quality is also fixed at initialization and does not track the policy as its output distribution shifts. PROF's claims have therefore not been tested with pass@$k$ diversity diagnostics or with judges from more than one model family, which is the gap our evaluation targets.

\end{document}